\documentclass{article}
\usepackage[utf8]{inputenc}
\usepackage[T1]{fontenc}
\usepackage{mathpazo}
\usepackage{microtype}
\usepackage{amsfonts}
\usepackage{amssymb}
\usepackage{amsmath}
\usepackage{graphicx}
\usepackage{array}
\usepackage{xcolor}
\usepackage{url}
\usepackage[verbose=true,letterpaper]{geometry}
\newgeometry{
    textheight=9in,
    textwidth=6in,
    top=1in,
    headheight=14pt,
    headsep=25pt,
    footskip=30pt
}
\usepackage{abstract}
\usepackage[square,numbers]{natbib}
\usepackage{enumitem}
\usepackage{booktabs}
\usepackage{multirow}
\usepackage{caption}
\usepackage{colortbl}
\usepackage{listings}

\definecolor{citecolor}{HTML}{0071BC}
\definecolor{rowhl}{HTML}{EFF6FF}
\definecolor{rowmllm}{HTML}{FEF2F2}
\definecolor{rowsub}{HTML}{F9FAFB}

\usepackage[pagebackref=true,colorlinks,citecolor=citecolor,urlcolor=magenta,linkcolor=magenta]{hyperref}

\title{
\textbf{
Benchmarking Video Reward Models \\ Against Human Preference
}
}

\author{
\normalsize{}
Xianpan Zhou
\\
\vspace{1.5mm}
\small\texttt{zhouxianpan@vip.qq.com}
\vspace{-4mm}
}

\date{}
\begin{document}

\maketitle

\begin{abstract}
\noindent
Reinforcement learning (RL) post-training for video generation relies heavily on automatic reward models, yet their ability to recover human preference rankings across modern generators and how they compare with frontier multimodal LLMs (MLLMs) remains poorly understood.
We audit 15 open-source reward and quality models (7 video RL reward models, 5 image preference scorers, 2 MLLM quality models, and DOVER) alongside 3 frontier pairwise MLLM judges (GPT-6.3 Astra, Gemini 4 Neon, and vision-only Qwen4-Max) on 3,915 videos from 50 generators across 113 unique prompts against 6 Artificial Analysis (AA) human Elo leaderboards, using unified same-prompt Bradley--Terry maximum likelihood estimation (BT-MLE). Three findings emerge:
(1)~Across the four primary generation tracks (Main-4), native video reward models (VideoScore-v1.1 and VisionReward-Video) outperform image scorers and perceptual quality judges.
(2)~On a common 2,883-battle cross-generator schedule, reference-conditioned MLLM judges substantially exceed all open-source baselines: GPT-6.3 Astra reaches Main-4 $\rho = +0.862$ ($+0.321$ over matched VideoScore-v1.1), with no statistically resolved model-level difference vs.\ Gemini 4 Neon ($+0.842$; $\Delta\rho = +0.020$), while vision-only Qwen4-Max ($+0.722$) drops to $38\%$--$58\%$ agreement with Astra on audio-decisive battles vs.\ $73\%$--$80\%$ otherwise.
(3)~When quality gaps among generators narrow within the Top-15 frontier (Elo spread $44$--$56$ points), fine-grained ranking discrimination remains difficult and statistically uncertain for all evaluators, including frontier MLLMs.
\end{abstract}

\section{Introduction}
\label{sec:intro}

Reinforcement learning (RL) post-training---including Direct Preference Optimization (DPO)~\citep{rafailov2023dpo} and Group Relative Policy Optimization (GRPO)~\citep{shao2024deepseekmath}---increasingly drives capability gains in generative video models~\citep{liu2025videoalign,he2025videoscore2,wang2025unifiedrewardthink,xu2024visionreward,lian2025solireward}. Because direct human evaluation is too costly and slow to scale inside online RL loops, training pipelines rely on automatic evaluators spanning four open-source paradigms:
(i)~native \emph{video RL reward models} using binary checklists~\citep{xu2024visionreward}, continuous multi-head regression~\citep{he2024videoscore}, Bradley--Terry/HPQA scalar heads~\citep{liu2025videoalign,lian2025solireward}, pointwise MLLM scoring~\citep{wang2025unifiedreward}, or generative chain-of-thought (CoT) scoring~\citep{he2025videoscore2};
(ii)~frame-level \emph{image preference scorers} built on CLIP~\citep{radford2021clip,kirstain2023pickapic,wu2023hpsv2,schuhmann2022aesthetic}, BLIP~\citep{li2022blip,xu2023imagereward}, or 7B MLLMs~\citep{ma2025hpsv3};
(iii)~\emph{MLLM perceptual quality models}~\citep{wu2024qalign,you2025deqascore}; and
(iv)~classical no-reference \emph{UGC VQA} networks~\citep{wu2023dover}.

\paragraph{Related work and motivation.}
Existing video evaluation benchmarks such as VBench~\citep{huang2024vbench}, EvalCrafter~\citep{liu2024evalcrafter}, and VideoScore~\citep{he2024videoscore} were largely built around earlier text-to-video (T2V) generators, whereas human preference arenas~\citep{chiang2024chatbotarena,jiang2024genaiarena,artificialanalysis2026video} continuously evaluate the latest models across T2V, image-to-video (I2V), video editing, and native audio generation. Alongside dedicated open-source reward models, direct pairwise judging with proprietary frontier MLLMs~\citep{zheng2023llmasajudge,wang2023fair} has also become a common evaluation practice, yet how closely these two families correlate with human preference rankings on the latest generators has not been systematically compared under a unified protocol.

In this work, we benchmark 15 open-source reward and quality models alongside 3 frontier proprietary MLLM judges (GPT-6.3 Astra, Gemini 4 Neon, and Qwen4-Max) on 3,915 videos from 50 generators across 113 unique prompts against 6 Artificial Analysis (AA) human Elo leaderboards~\citep{artificialanalysis2026video}, measuring human-preference alignment uniformly via same-prompt Bradley--Terry MLE.

\section{Evaluation Methodology}
\label{sec:method}

\subsection{Dataset and Human Preference Ground Truth}

We pair human preference leaderboards from the Artificial Analysis (AA) Video Benchmark~\citep{artificialanalysis2026video} (snapshot archived November 26, 2026) with a matched multi-track corpus of 113 unique prompts and 3,915 labeled videos produced by 50 contemporary generators (including \emph{Utopai X}, \emph{MAGI-2}, \emph{HeyGen Video 1}, \emph{Wan 3.0}, \emph{Kling 4.0}, \emph{Kling 3.0 Omni}, \emph{MiniMax H3}, \emph{Hyperflow H3}, \emph{Veo 3.1}, \emph{Sora 2}, \emph{Dreamina Seedance 2.0/2.5}, \emph{Vidu Q3 Pro}, \emph{PixVerse V6}, and \emph{LTX-2.5}). Per Artificial Analysis's documented video benchmarking methodology~\citep{artificialanalysis2026video}, each track aggregates blind side-by-side comparisons from validated private evaluators into separate Bradley--Terry~\citep{bradley1952rank} Elo ratings~\citep{elo1978rating} with $95\%$ confidence half-widths ($\text{CI}$).

Table~\ref{tab:dataset} summarizes all six tracks. The four primary generation tracks (\textbf{Main-4}: \texttt{T2V-audio}, \texttt{T2V-noaudio}, \texttt{I2V-audio}, \texttt{I2V-noaudio}) contain $39$--$45$ matched models each ($661$--$1{,}212$ videos per track) and serve as our primary high-power endpoint. The two small-sample Video Editing tracks ($n=12$ and $n=10$ generators) are reported as exploratory alongside unweighted \textbf{All-6} and inverse-variance Fisher-$z$ weighted averages.

\begin{table}[h]
\centering
\caption{Evaluation corpus and matched Artificial Analysis (AA) human Elo leaderboards across all six tracks (November 26, 2026 snapshot; *exploratory).}
\label{tab:dataset}
\small
\resizebox{\linewidth}{!}{%
\begin{tabular}{llrrrrrr}
\toprule
\textbf{Track ID} & \textbf{Modality / Task} & \textbf{Prompts} & \textbf{Videos} & \textbf{Models} & \textbf{Elo Range} & \textbf{Spread} & \textbf{Mean CI} \\
\midrule
\texttt{T2V-audio}       & Text-to-Video (With Audio) & 50 & 1,151 & 39 & 829--1,175 & 346 & $\pm 12.4$ \\
\texttt{T2V-noaudio}     & Text-to-Video (No Audio)   & 27 &   774 & 44 & 801--1,145 & 344 & $\pm 14.2$ \\
\texttt{I2V-audio}       & Image-to-Video (With Audio)& 50 & 1,212 & 40 & 829--1,163 & 334 & $\pm 13.4$ \\
\texttt{I2V-noaudio}     & Image-to-Video (No Audio)  & 26 &   661 & 45 & 812--1,153 & 341 & $\pm 14.6$ \\
\midrule
\texttt{Editing-audio}*  & Video Editing (With Audio) &  7 &    64 & 12 & 1,000--1,216 & 216 & $\pm 8.8$ \\
\texttt{Editing-noaudio}*& Video Editing (No Audio)   &  6 &    53 & 10 & 1,000--1,167 & 167 & $\pm 14.4$ \\
\midrule
\textbf{Total / Unique}  & \textbf{All 6 Tracks}      & \textbf{113} & \textbf{3,915} & \textbf{50} & -- & -- & $\pm 13.0$ \\
\bottomrule
\end{tabular}%
}
\end{table}

\subsection{Evaluated Open-Source Reward Models and Inference Protocol}

We evaluate 15 open-source reward and quality models using their official pretrained checkpoints and recommended video/frame sampling settings (Table~\ref{tab:evaluators}). Evaluations were executed on NVIDIA L4 (24\,GB) and A100-SXM4 (40\,GB) GPUs across all 3,915 videos.

\begin{table}[t]
\centering
\caption{Overview of the 15 evaluated open-source reward and quality models across four paradigms.}
\label{tab:evaluators}
\footnotesize
\setlength{\tabcolsep}{4.0pt}
\resizebox{\linewidth}{!}{%
\begin{tabular}{llllcl}
\toprule
\textbf{Model} & \textbf{Paradigm} & \textbf{Backbone (Params)} & \textbf{Sampling} & \textbf{GPU} & \textbf{Primary / Sub-Dimensions} \\
\midrule
VideoScore-v1.1~\citep{he2024videoscore} & Video RL Reg. & Mantis-Idefics2 (8B) & 16 uniform f. & A100 & VQ, TC, DD, T2V, FC, Avg \\
VisionReward-Video~\citep{xu2024visionreward} & Video RL Checklist & CogVLM2-Video (13B) & 1\,fps ($\le$24f) & A100 & 29 Qs (Disc., Soft, YesRate) \\
SoliReward~\citep{lian2025solireward} & Video RL HPQA & InternVL3-1B ($\times 2$) & 8 uniform f. & A100 & Phy-Deform, TA, Avg \\
UnifiedRew.-2.0 (Q3VL)~\citep{wang2025unifiedreward} & Video RL Direct & Qwen3-VL-8B (8B) & 16f, 384px & A100 & Align, Phys, Style, Avg \\
VideoReward~\citep{liu2025videoalign} & Video RL Scalar & Qwen2-VL-2B (2.2B) & 2\,fps, 200Kpx & L4 & VQ, MQ, TA, Overall \\
VideoScore2~\citep{he2025videoscore2} & Video RL CoT & Qwen2.5-VL-7B (8.3B) & 2\,fps, CoT & L4 & VQ, T2V, Phys (soft), Avg \\
UnifiedRew.-2.0 (Q2.5)~\citep{wang2025unifiedreward} & Video RL Direct & Qwen2.5-VL-7B (8.3B) & 16f, 384px & L4 & Align, Phys, Style, Avg \\
\midrule
PickScore v1~\citep{kirstain2023pickapic} & Image Pref. & CLIP ViT-H/14 (986M) & 8 uniform f. & L4 & Frame-mean logit \\
LAION-Aesthetic~\citep{schuhmann2022aesthetic,schuhmann2022laion5b} & Image Aes. & CLIP ViT-L/14 (428M) & 8 uniform f. & L4 & Frame-mean aesthetic \\
ImageReward v1.0~\citep{xu2023imagereward} & Image Pref. & BLIP-Large (450M) & 8 uniform f. & A100 & Frame-mean reward \\
HPSv3~\citep{ma2025hpsv3} & MLLM Image RM & Qwen2-VL-7B (8.3B) & 8 uniform f. & A100 & Frame-mean BT $\mu$ \\
HPSv2 v2.1~\citep{wu2023hpsv2} & Image Pref. & CLIP ViT-H/14 (986M) & 8 uniform f. & L4 & Frame-mean pref. \\
\midrule
One-Align / Q-Align~\citep{wu2024qalign} & MLLM Percept. & mPLUG-Owl2 (7B) & 8 uniform f. & A100 & Video VQA, IAA, IQA \\
DeQA-Score-Mix3~\citep{you2025deqascore} & MLLM Percept. & mPLUG-Owl2 (7B) & 8 uniform f. & A100 & Dist.-regressed IQA \\
DOVER~\citep{wu2023dover} & Classical VQA & Swin-T+ConvNeXt (50M) & Multi-view & L4 & Tech, Aes, Fused \\
\bottomrule
\end{tabular}%
}
\end{table}

\paragraph{Protocol details.}
(i)~VideoScore-v1.1 outputs 5 continuous heads (Visual Quality, Temporal Consistency, Dynamic Degree, T2V Alignment, Factual Consistency) averaged into its primary overall score.
(ii)~VisionReward-Video evaluates all 29 official binary checklist questions weighted by official \texttt{weight.json}, reusing the shared visual KV-prefix across the 29 question suffixes per clip; we record official discrete ($+1/-1$), normalized continuous probability $2P(\text{yes}\mid\{\text{yes,no}\})-1$, and unweighted yes-rate scores.
(iii)~SoliReward runs both official \texttt{InternVL3-1B} HPQA heads (\texttt{physics-deformity} and \texttt{text\_alignment}) and averages them.
(iv)~UnifiedReward-2.0 evaluates both \texttt{qwen3vl-8b} and \texttt{qwen-7b}~\citep{bai2025qwen25vl} using the official 16-frame ($384\text{px}$ max side) pointwise prompt.
(v)~VideoReward uses official standardized sums; VideoScore2 uses official probability-weighted soft expected scores over the 1--5 score tokens.
(vi)~Frame-level image scorers and One-Align sample 8 uniform frames per video. Throughout, we distinguish our 15 primary evaluator configurations from 40 exploratory scalar metrics (all primary composites plus individual sub-dimensions).

\subsection{Same-Prompt Bradley--Terry MLE Aggregation and Alignment Metrics}

Because arena logs are sparse and unbalanced across prompts---and because Artificial Analysis human leaderboards are themselves constructed from same-prompt pairwise comparisons---evaluating models via cross-prompt score averages confounds generator quality with prompt difficulty and nonlinear score scales. We therefore aggregate \emph{every} evaluator strictly through same-prompt Bradley--Terry maximum likelihood estimation (BT-MLE)~\citep{bradley1952rank}.

Within each track $t$, every same-prompt comparison between two distinct generators $(i, j)$ on prompt $p$ yields an outcome $S_{ij} \in \{1, 0.5, 0\}$ (determined by $s_{i,p} \gtrless s_{j,p}$ for pointwise reward models, or by the blind verdict for pairwise MLLM judges). Accumulating weighted wins $W_{ij}$ and match counts $N_{ij}$ across all same-prompt pairs in track $t$, we solve the strictly convex regularized Bradley--Terry objective via L-BFGS-B:
\begin{equation}
    \hat{\beta} = \arg\min_{\beta \in \mathbb{R}^M} \sum_{i < j} \Big[ N_{ij} \ln\!\big(1 + e^{\beta_i - \beta_j}\big) - W_{ij}(\beta_i - \beta_j) \Big] + \frac{\lambda}{2}\|\beta\|_2^2, \qquad
    \text{Elo}_i = 1000 + \frac{400}{\ln 10}\big(\hat{\beta}_i - \bar{\hat{\beta}}\big),
\end{equation}
with $\lambda = 10^{-4}$ for numerical stability on near-separable edge cases. We use two consistent instantiations:
(a)~\textbf{Full-pair prompt-uniform BT-MLE} (Sections~\ref{sec:results}--\ref{sec:diagnostics}), which aggregates every same-prompt pair $(i, j)$ in the 3,915-video corpus with prompt-uniform weight $w_p = 100 / \binom{k_p}{2}$ so each prompt contributes equal total mass; and
(b)~\textbf{Matched-schedule BT-MLE} (Section~\ref{sec:mllm_judge}), which places all 18 evaluators (3 MLLM judges and 15 open-source RMs) on the exact same $2{,}883$-battle cross-generator schedule with unit weight $1$ per battle.

Generator-level alignment against AA human Elo is measured via:
(1)~Spearman rank correlation ($\rho$) with $95\%$ percentile bootstrap CIs~\citep{efron1993bootstrap} (in Section~\ref{sec:mllm_judge} we use shared-generator bootstrapping, $B = 2{,}000$ resamples of the 50 unique generator identities shared across tracks);
(2)~Kendall rank correlation ($\tau_b$);
(3)~CI-filtered pairwise ranking accuracy ($\text{Acc}_{\text{sig}}$), the fraction of model pairs $(i,j)$ satisfying $|\text{Elo}_i - \text{Elo}_j| > \sqrt{\text{CI}_i^2 + \text{CI}_j^2}$ ordered correctly (with $0.5$ tie credit); and
(4)~tier-stratified correlation, splitting each Main-4 track into Top-15 vs.\ Rank 16+ generators, supplemented by Top-10/15/20/25 cutoff sensitivity and simulated AA test-retest reliability.

\section{Open-Source Reward Model Alignment Results}
\label{sec:results}

\begin{figure}[t]
\centering
\includegraphics[width=\linewidth]{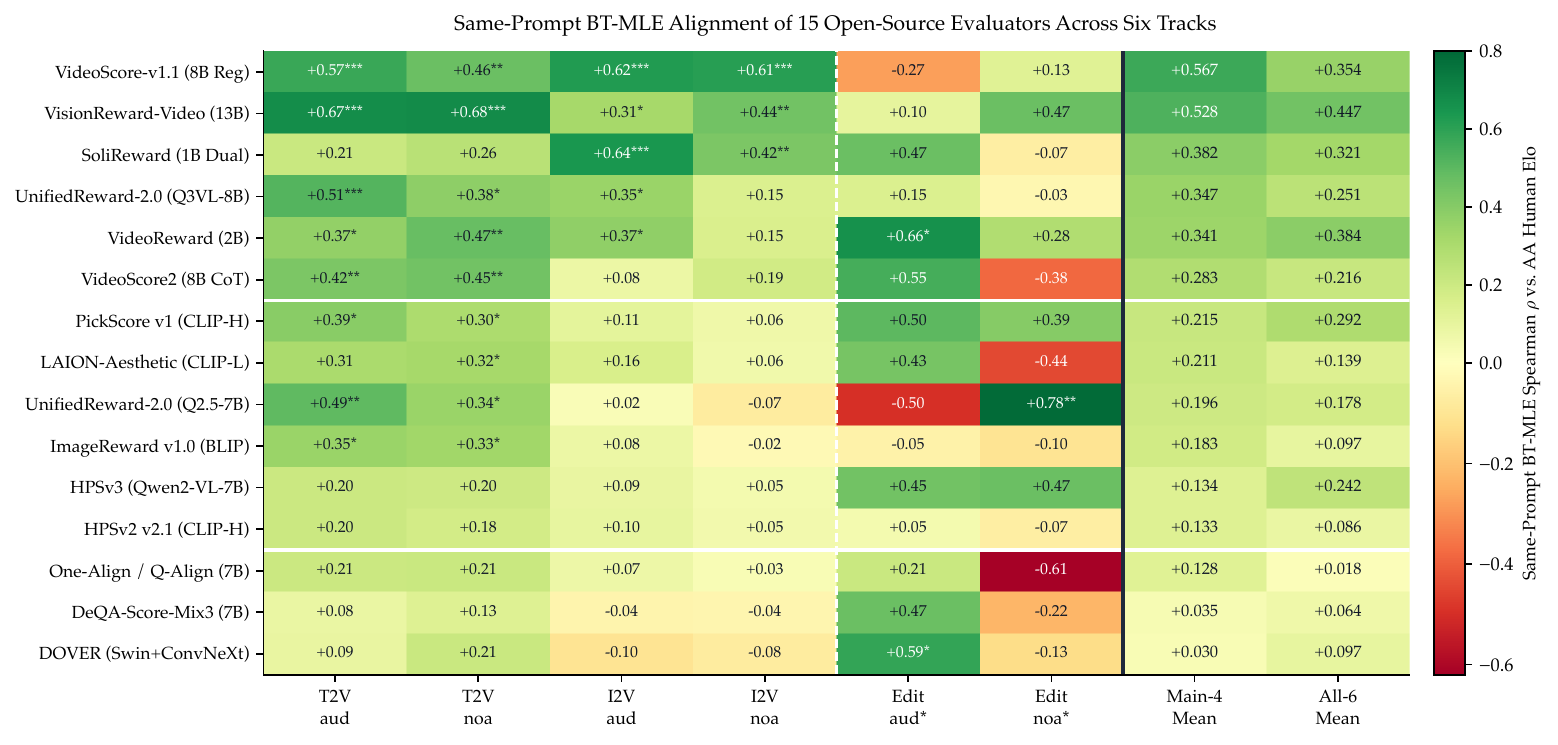}
\caption{Same-prompt BT-MLE Spearman rank correlation ($\rho$) of all 15 open-source evaluators against AA human Elo across six tracks (stars indicate unadjusted two-sided $p < 0.05/0.01/0.001$). Six of seven native Video RL RMs occupy Ranks 1--6.}
\label{fig:heatmap}
\end{figure}

\begin{table}[t]
\centering
\caption{Alignment of the 15 open-source evaluators under full-pair same-prompt BT-MLE, ranked by Main-4 Spearman $\rho$ (Fisher-$z$ weighted All-6 in parentheses).}
\label{tab:main_results}
\footnotesize
\setlength{\tabcolsep}{3.0pt}
\resizebox{\linewidth}{!}{%
\begin{tabular}{rlccccccc}
\toprule
\textbf{Rk} & \textbf{Reward Model} & \textbf{Main-4 $\rho$} & \textbf{95\% Boot.\ CI} & \textbf{Main-4 $\tau_b$} & \textbf{$\text{Acc}_{\text{sig}}$} & \textbf{Top-15 $\rho$} & \textbf{Rank 16+ $\rho$} & \textbf{All-6 $\rho$ (Fisher-$z$)} \\
\midrule
\rowcolor{rowhl}
1 & VideoScore-v1.1 (8B Reg) & \textbf{+0.567} & $[+0.426, +0.670]$ & \textbf{+0.412} & \textbf{74.2\%} & $+0.061$ & $+0.588$ & $+0.354$ ($+0.520$) \\
\rowcolor{rowhl}
2 & VisionReward-Video (13B) & $+0.528$ & $[+0.375, +0.640]$ & $+0.381$ & $71.8\%$ & $-0.041$ & \textbf{+0.594} & \textbf{+0.447} (\textbf{+0.523}) \\
3 & SoliReward (1B Dual) & $+0.382$ & $[+0.234, +0.500]$ & $+0.271$ & $65.4\%$ & $-0.132$ & $+0.191$ & $+0.321$ ($+0.383$) \\
4 & UnifiedReward-2.0 (Q3VL-8B) & $+0.347$ & $[+0.184, +0.479]$ & $+0.243$ & $64.4\%$ & $+0.055$ & $+0.496$ & $+0.251$ ($+0.323$) \\
5 & VideoReward (2B) & $+0.341$ & $[+0.170, +0.485]$ & $+0.228$ & $63.4\%$ & $+0.036$ & $+0.553$ & $+0.384$ ($+0.360$) \\
6 & VideoScore2 (8B CoT) & $+0.283$ & $[+0.122, +0.421]$ & $+0.189$ & $61.3\%$ & $-0.132$ & $+0.426$ & $+0.216$ ($+0.280$) \\
\midrule
7 & PickScore v1 (CLIP-H) & $+0.215$ & $[+0.043, +0.366]$ & $+0.130$ & $57.9\%$ & $-0.055$ & $+0.420$ & $+0.292$ ($+0.240$) \\
8 & LAION-Aesthetic (CLIP-L) & $+0.211$ & $[+0.036, +0.365]$ & $+0.135$ & $57.7\%$ & $-0.141$ & $+0.423$ & $+0.139$ ($+0.196$) \\
9 & UnifiedReward-2.0 (Q2.5-7B)$^\dagger$ & $+0.196$ & $[+0.053, +0.325]$ & $+0.141$ & $57.4\%$ & \textbf{+0.318} & $+0.321$ & $+0.178$ ($+0.197$) \\
10 & ImageReward v1.0 (BLIP) & $+0.183$ & $[+0.008, +0.330]$ & $+0.118$ & $56.8\%$ & $-0.057$ & $+0.333$ & $+0.097$ ($+0.161$) \\
11 & HPSv3 (Qwen2-VL-7B) & $+0.134$ & $[-0.046, +0.294]$ & $+0.078$ & $54.8\%$ & $-0.138$ & $+0.361$ & $+0.242$ ($+0.165$) \\
12 & HPSv2 v2.1 (CLIP-H) & $+0.133$ & $[-0.047, +0.288]$ & $+0.085$ & $55.1\%$ & $-0.116$ & $+0.274$ & $+0.086$ ($+0.120$) \\
\midrule
13 & One-Align / Q-Align (7B) & $+0.128$ & $[-0.033, +0.285]$ & $+0.094$ & $55.7\%$ & $+0.023$ & $+0.365$ & $+0.018$ ($+0.098$) \\
14 & DeQA-Score-Mix3 (7B) & $+0.035$ & $[-0.131, +0.201]$ & $+0.027$ & $51.7\%$ & $-0.061$ & $+0.365$ & $+0.064$ ($+0.049$) \\
15 & DOVER (ConvNeXt+Swin) & $+0.030$ & $[-0.131, +0.192]$ & $+0.015$ & $51.0\%$ & $-0.214$ & $+0.283$ & $+0.097$ ($+0.059$) \\
\midrule
\rowcolor{rowsub}
-- & \textbf{All-7 Video RL RM Mean} & $+0.378$ & -- & $+0.266$ & $65.4\%$ & $+0.023$ & $+0.453$ & $+0.307$ ($+0.369$) \\
\bottomrule
\multicolumn{9}{l}{\scriptsize $^\dagger$Native Video RL RM whose BT-MLE rank drops below PickScore and LAION-Aesthetic due to tightly clustered I2V scores under pairwise comparison.}
\end{tabular}%
}
\end{table}

Table~\ref{tab:main_results} and Figures~\ref{fig:heatmap} summarize the alignment fidelity and paired comparisons of all 15 open-source evaluators under full-pair same-prompt BT-MLE, revealing five main findings:

\begin{enumerate}[leftmargin=1.5em,itemsep=0.25em]
    \item \textbf{Native Video RL RMs lead static image and perceptual baselines.} Six of the seven native Video RL RMs occupy Ranks 1--6 (Main-4 $\rho = +0.283$--$+0.567$; mean $+0.378$), clearly ahead of static image scorers ($+0.133$--$+0.215$) and perceptual quality models ($+0.030$--$+0.128$). Only UnifiedReward-2.0 (Q2.5-7B) ($+0.196$, Rank 9) drops into the image tier due to tightly clustered I2V scores that amplify near-tie noise.
    \item \textbf{Continuous regression and checklist RMs top all open-source baselines.} VideoScore-v1.1 (8B) ranks \#1 on Main-4 ($\rho = \mathbf{+0.567}$, CI $[+0.426, +0.670]$, $\text{Acc}_{\text{sig}} = 74.2\%$), with balanced accuracy across all four tracks. VisionReward-Video (13B) is close behind at \#2 on Main-4 ($+0.528$; $P(\text{VS1.1} > \text{VisR}) = 68.7\%$) while leading All-6 ($\mathbf{+0.447}$, Fisher-$z$ $+0.523$) and both T2V tracks ($+0.67 / +0.68$).
    \item \textbf{Continuous VideoScore-v1.1 significantly outperforms generative VideoScore2.} Single-pass VideoScore-v1.1 ($+0.567$, $0.74\text{ s/vid}$ on A100) exceeds CoT VideoScore2 ($+0.283$, $56.94\text{ s/vid}$ on L4) by $\Delta\rho = \mathbf{+0.284}$ (within-track CI $[+0.098, +0.458]$, $P = 99.9\%$; shared-generator CI $[+0.044, +0.526]$, $P = 98.7\%$). While differences in backbone, training data, sampling, and GPU make this a paired system comparison rather than a controlled CoT ablation, lightweight 1B SoliReward ($+0.382$) and 2B VideoReward ($+0.341$) also beat VideoScore2.
    \item \textbf{Backbone scaling helps video RMs, but not static image RM transfer.} Upgrading UnifiedReward-2.0 from Qwen2.5-VL-7B ($+0.196$) to Qwen3-VL-8B ($+0.347$) adds $+0.151$ Main-4 $\rho$ (CI $[-0.012, +0.305]$, $P = 95.8\%$). In contrast, scaling frame-level image scoring from CLIP HPSv2 ($+0.133$) to 7B MLLM HPSv3 ($+0.134$; $\Delta\rho = +0.000$) yields zero transfer gain on video.
    \item \textbf{Perceptual quality models correlate weakly with aggregate preference.} Classical DOVER ($+0.030$) and 7B MLLM quality models DeQA-Score-Mix3 ($+0.035$) and One-Align ($+0.128$) show weak overall ranking correlation, though they may remain useful as auxiliary anti-artifact terms in multi-objective RL.
\end{enumerate}

\section{Diagnostic Analyses of Open-Source Reward Models}
\label{sec:diagnostics}

\subsection{Reduced Top-15 Frontier Discrimination and Ceiling Compression}

\begin{figure}[t]
\centering
\includegraphics[width=\linewidth]{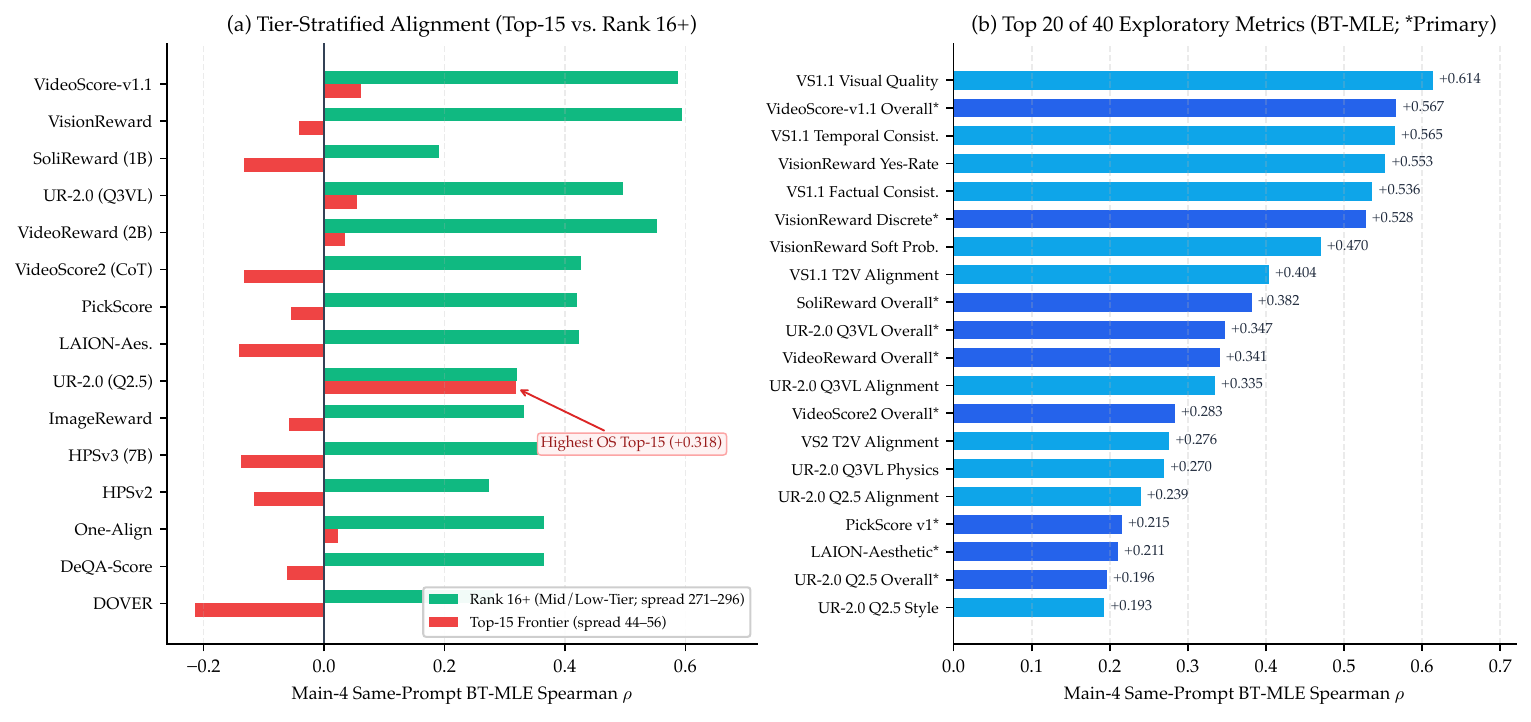}
\caption{\textbf{(a)} Tier-stratified open-source alignment (same-prompt BT-MLE): most models separate Rank 16+ generators cleanly (Elo spread $271$--$296$) yet drop near zero or negative inside Top-15 (Elo spread $44$--$56$; 10 of 15 strictly negative). \textbf{(b)} Top 20 of 40 exploratory scalar metrics under same-prompt BT-MLE, led by \texttt{VS1.1-VQ} ($+0.614$), \texttt{VS1.1-Overall} ($+0.567$), \texttt{VS1.1-TC} ($+0.565$), and \texttt{VisionReward Yes-Rate} ($+0.553$).}
\label{fig:frontier}
\end{figure}

Stratifying each Main-4 leaderboard into Top-15 vs.\ Rank 16+ exposes sharp rank-range differences (Figure~\ref{fig:frontier}(a), Table~\ref{tab:main_results}):
\begin{itemize}[leftmargin=1.4em,itemsep=0.25em]
    \item \textbf{Strong Rank 16+ separation vs.\ weak Top-15 discrimination:} Across Rank 16+ (Elo spread $271$--$296$; AA test-retest $\rho_{\text{retest}} = 0.99$), most models separate mid- from low-tier generators reliably (VisionReward $+0.594$, VideoScore-v1.1 $+0.588$, VideoReward $+0.553$). Inside Top-15, however, 14 of 15 open-source models drop near zero or negative (10 strictly negative), with only UnifiedReward-2.0 (Q2.5-7B) reaching $+0.318$.
    \item \textbf{Range restriction and score ceilings:} Top-15 spans only 44--56 Elo points, lowering simulated AA test-retest reliability to $0.74$--$0.82$ (with two-sided $\alpha=0.05$ critical $|\rho| \approx 0.52$ at $n=15$). Compounding this, raw scores exhibit severe ceiling saturation: \texttt{VideoScore2} weighted VQ hits its exact maximum ($5.0$) on $51.0\%$ of clips (tie rate $13.5\%$--$16.2\%$), and \texttt{One-Align VQA} crowds tightly near $5.0$ ($\text{median} = 4.797$, $\text{skew} = -1.13$).
\end{itemize}

\subsection{Exploratory Audit Across 40 Scalar Metrics}

Expanding our 15 primary configurations to all 40 scalar metrics (Figure~\ref{fig:frontier}(b)) highlights three post-hoc patterns:
\begin{enumerate}[leftmargin=1.5em,itemsep=0.25em]
    \item \textbf{Continuous visual/temporal heads and unweighted checklists lead.} \texttt{VideoScore-v1.1 Visual Quality} (\texttt{vs1\_vq}) ranks \#1 overall at $\mathbf{+0.614}$ ($+0.605$ on matched battles), followed by \texttt{vs1\_overall} ($+0.567$), \texttt{vs1\_tc} ($+0.565$), and unweighted \texttt{VisionReward Yes-Rate} ($+0.553$). Because sub-dimensions are identified post hoc, we keep pre-specified primary configurations as our main baselines.
    \item \textbf{Prompt alignment outranks style within each pointwise VLM.} Alignment heads consistently beat style and visual-quality heads within UnifiedReward-Q3VL (\texttt{ur3\_align} $+0.335$), UnifiedReward-Q2.5 ($+0.239$), and VideoScore2 ($+0.276$).
    \item \textbf{SoliReward's signal comes from its physics-deformity head.} Its 1B physics-deformity head drives its I2V accuracy, whereas its Chinese-prompted text-alignment head contributes little on English prompts.
\end{enumerate}

\subsection{T2V vs.\ I2V Specialization and Residual Bias Analysis}

\begin{figure}[t]
\centering
\includegraphics[width=\linewidth]{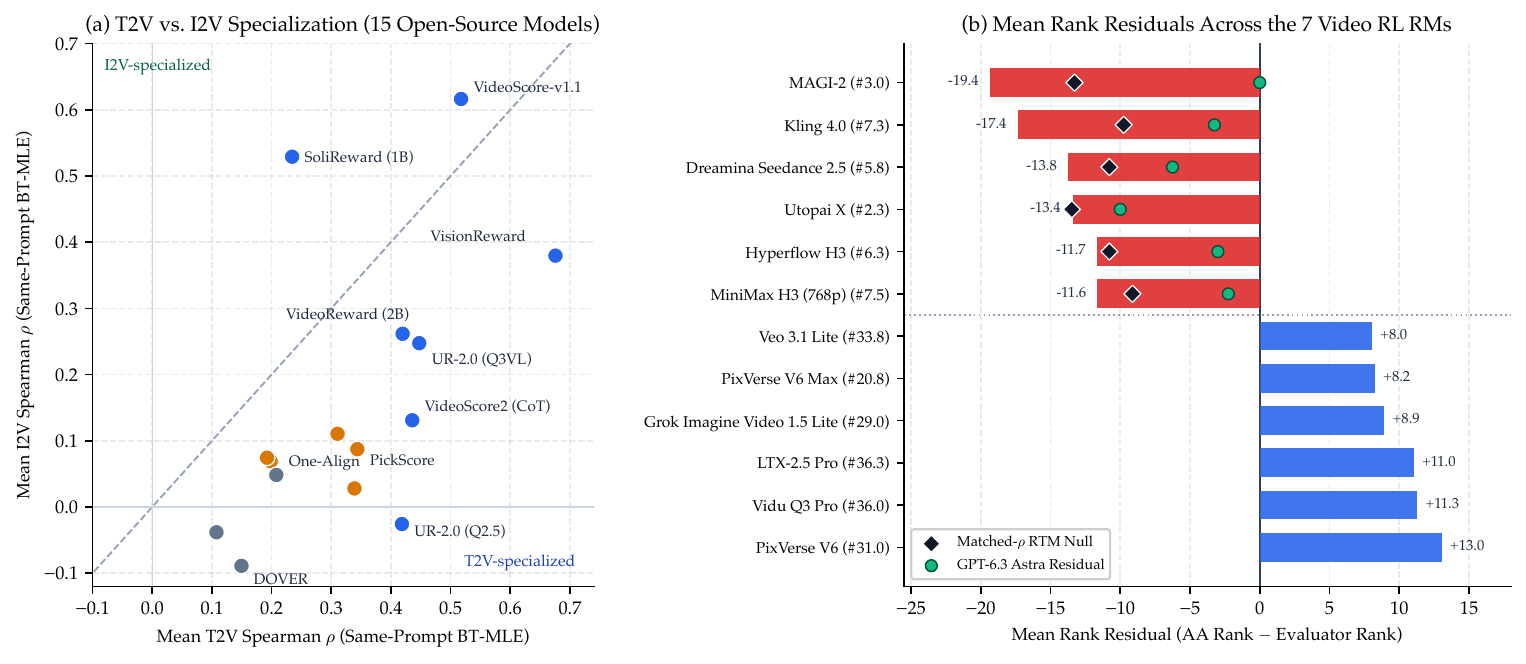}
\caption{\textbf{(a)} T2V vs.\ I2V specialization (same-prompt BT-MLE): checklist/alignment RMs lead T2V while continuous temporal/physics RMs lead I2V; all eight image/perceptual models drop to $\le +0.11$ on I2V. \textbf{(b)} Mean rank residuals across the 7 Video RL RMs (BT-MLE), alongside the simulated matched-$\rho$ RTM null (black diamonds) and GPT-6.3 Astra residuals (green circles).}
\label{fig:modality_bias}
\end{figure}

Figure~\ref{fig:modality_bias} highlights two structural patterns across the 15 open-source models:
\begin{enumerate}[leftmargin=1.5em,itemsep=0.25em]
    \item \textbf{T2V vs.\ I2V specialization (Figure~\ref{fig:modality_bias}(a)).} Checklist and alignment RMs excel on T2V (VisionReward $+0.676$ vs.\ $+0.380$ I2V; UnifiedReward-Q3VL $+0.447$ vs.\ $+0.247$), whereas temporal and physics-deformity RMs lead I2V (VideoScore-v1.1 $+0.616$ vs.\ $+0.518$ T2V; SoliReward $+0.529$ vs.\ $+0.234$). Because I2V fixes the initial keyframe, all eight image/perceptual models drop to $\le +0.11$, and none of the 15 open-source models conditions on the reference image $I_0$ or audio.
    \item \textbf{Rank residuals vs.\ regression-to-the-mean null (Figure~\ref{fig:modality_bias}(b)).} Across the seven Video RL RMs, top flagships exhibit large negative mean rank residuals ($\text{AA Rank} - \text{RM Rank}$), led by \emph{MAGI-2} ($-19.4$), \emph{Kling 4.0} ($-17.4$), \emph{Seedance 2.5} ($-13.8$), and \emph{Utopai X} ($-13.4$). A matched-$\rho$ Gaussian regression-to-the-mean (RTM) null (black diamonds: $-9.8$ to $-13.5$) explains nearly all of \emph{Utopai X}'s residual ($-13.4$ vs.\ $-13.5$), but leaves $6$--$8$ ranks of excess under-rating on \emph{MAGI-2} and \emph{Kling 4.0}. GPT-6.3 Astra (green circles) reduces these residuals sharply (\emph{MAGI-2} $0.0$, \emph{Hyperflow H3} $-3.0$, \emph{Kling 4.0} $-3.3$).
\end{enumerate}

\section{Reference-Conditioned Pairwise MLLM Judges}
\label{sec:mllm_judge}

Open-source pointwise reward models reach at most Main-4 BT-MLE $\rho = +0.567$ (full pairs) and $+0.542$ (matched battles). To evaluate whether substantially higher human-ranking recovery is achievable with contemporary multimodal systems---establishing a frontier reference point rather than a theoretical ceiling---we benchmark three frontier MLLM-as-a-Judge systems~\citep{zheng2023llmasajudge} in blind side-by-side battles across all six tracks.

\subsection{Matched-Schedule Pairwise Protocol and Judge Harnesses}

To place MLLM judges and open-source RMs on a common comparison graph, we evaluate all 18 evaluators on a common 2,883-battle cross-generator schedule:
\begin{itemize}[leftmargin=1.4em,itemsep=0.2em]
    \item \textbf{Matched 6-track schedule:} We construct degree-balanced greedy same-prompt schedules of 600 battles per Main-4 track ($26$--$31$ battles per generator) plus exhaustive cross-generator pairs for Editing (\texttt{Editing-audio}: $272$ pairs; \texttt{Editing-noaudio}: $211$ pairs). Candidate identities are stripped and A/B positions randomized per battle. Unlike all 15 open-source RMs, MLLM judges receive the reference starting image $I_0$ on I2V tracks and the source video $V_0$ on Editing tracks. Open-source RM scores are replayed on the exact same scheduled video pairs with unit weights ($1$ per battle) and half-credit ties under the identical BT-MLE solver.
    \item \textbf{Three frontier MLLM judges:}
    (1)~GPT-6.3 Astra (\texttt{high} reasoning effort, agentic \texttt{video\_view} tool) inspects video frames and native audio on demand ($49.5\%$ A, $50.5\%$ B, $0.0\%$ tie);
    (2)~Gemini 4 Neon natively ingests full \texttt{.mp4} files with synchronized video and audio ($50.8\%$ A, $49.0\%$ B, $0.2\%$ tie); and
    (3)~Qwen4-Max (Vision-Only) evaluates video frames without audio via native \texttt{video\_url} API (\texttt{temperature=0.2}; $50.4\%$ A, $49.3\%$ B, $0.3\%$ tie; averaging $14.9\text{K}$ tokens/battle across $43.1\text{M}$ total tokens with $27.7\%$ prompt-cache hit rate).
    \item \textbf{Rubric design and order balance:} All three judges share identical visual, prompt-adherence, reference-preservation, and decisiveness criteria (Appendix~\ref{app:prompts}). On With-Audio tracks, GPT-6.3 Astra and Gemini 4 Neon additionally evaluate audio-visual synchronization via an explicit \texttt{audio\_winner} field, whereas vision-only Qwen4-Max omits audio criteria. Aggregate A-selection frequencies lie within $1\text{ pp}$ of $50\%$ for all three judges (confirming full order invariance would require swapped-order re-evaluation~\citep{wang2023fair}).
\end{itemize}

\begin{table}[t]
\centering
\caption{Comparison of the 3 frontier MLLM judges and 7 open-source Video RL RMs on the common 2,883-battle schedule (matched same-prompt BT-MLE; best per column in \textbf{bold}; *exploratory).}
\label{tab:mllm_judge}
\footnotesize
\setlength{\tabcolsep}{2.6pt}
\resizebox{\linewidth}{!}{%
\begin{tabular}{lccccccccccc}
\toprule
\textbf{Evaluator} & \textbf{Matched Main-4 $\rho$ [95\% CI]} & \textbf{Full BT} & \textbf{$\text{Acc}_{\text{sig}}$} & \textbf{Top-15} & \textbf{All-6 (Fz)} & \textbf{T2V-a} & \textbf{T2V-n} & \textbf{I2V-a} & \textbf{I2V-n} & \textbf{Ed-a*} & \textbf{Ed-n*} \\
\midrule
\rowcolor{rowmllm}
GPT-6.3 Astra & \textbf{+0.862} $[+0.752,+0.909]$ & -- & \textbf{88.6\%} & \textbf{+0.415} & \textbf{+0.827} (\textbf{+0.857}) & \textbf{+0.879} & \textbf{+0.894} & \textbf{+0.832} & $+0.845$ & \textbf{+0.757} & \textbf{+0.758} \\
\rowcolor{rowmllm}
Gemini 4 Neon & $+0.842$ $[+0.738,+0.889]$ & -- & $87.4\%$ & $+0.294$ & $+0.767$ ($+0.837$) & $+0.843$ & $+0.892$ & $+0.761$ & \textbf{+0.874} & $+0.643$ & $+0.588$ \\
\rowcolor{rowmllm}
Qwen4-Max & $+0.722$ $[+0.568,+0.815]$ & -- & $80.1\%$ & $+0.329$ & $+0.696$ ($+0.732$) & $+0.718$ & $+0.801$ & $+0.557$ & $+0.810$ & $+0.629$ & $+0.661$ \\
\midrule
\rowcolor{rowhl}
VideoScore-v1.1 (8B) & $+0.542$ $[+0.328,+0.704]$ & $+0.567$ & $72.5\%$ & $+0.005$ & $+0.348$ ($+0.498$) & $+0.571$ & $+0.426$ & $+0.670$ & $+0.499$ & $-0.203$ & $+0.127$ \\
\rowcolor{rowhl}
VisionReward (13B) & $+0.476$ $[+0.298,+0.609]$ & $+0.528$ & $69.7\%$ & $+0.162$ & $+0.417$ ($+0.477$) & $+0.549$ & $+0.580$ & $+0.196$ & $+0.579$ & $+0.133$ & $+0.467$ \\
VideoReward (2B) & $+0.289$ $[+0.049,+0.488]$ & $+0.341$ & $61.6\%$ & $-0.003$ & $+0.338$ ($+0.313$) & $+0.418$ & $+0.395$ & $+0.274$ & $+0.071$ & $+0.706$ & $+0.164$ \\
UnifiedReward (Q3VL) & $+0.244$ $[+0.048,+0.432]$ & $+0.347$ & $60.1\%$ & $+0.126$ & $+0.176$ ($+0.225$) & $+0.384$ & $+0.253$ & $+0.259$ & $+0.082$ & $+0.207$ & $-0.127$ \\
UnifiedReward (Q2.5) & $+0.233$ $[+0.065,+0.388]$ & $+0.196$ & $59.2\%$ & $+0.191$ & $+0.192$ ($+0.222$) & $+0.405$ & $+0.417$ & $+0.208$ & $-0.096$ & $-0.524$ & $+0.745$ \\
VideoScore2 (8B CoT) & $+0.225$ $[+0.056,+0.377]$ & $+0.283$ & $59.1\%$ & $-0.168$ & $+0.192$ ($+0.228$) & $+0.255$ & $+0.358$ & $+0.032$ & $+0.255$ & $+0.490$ & $-0.236$ \\
SoliReward (1B) & $+0.183$ $[+0.022,+0.333]$ & $+0.382$ & $57.5\%$ & $-0.031$ & $+0.095$ ($+0.160$) & $+0.296$ & $+0.107$ & $+0.187$ & $+0.141$ & $+0.343$ & $-0.503$ \\
\bottomrule
\end{tabular}%
}
\end{table}

\begin{figure}[t]
\centering
\includegraphics[width=\linewidth]{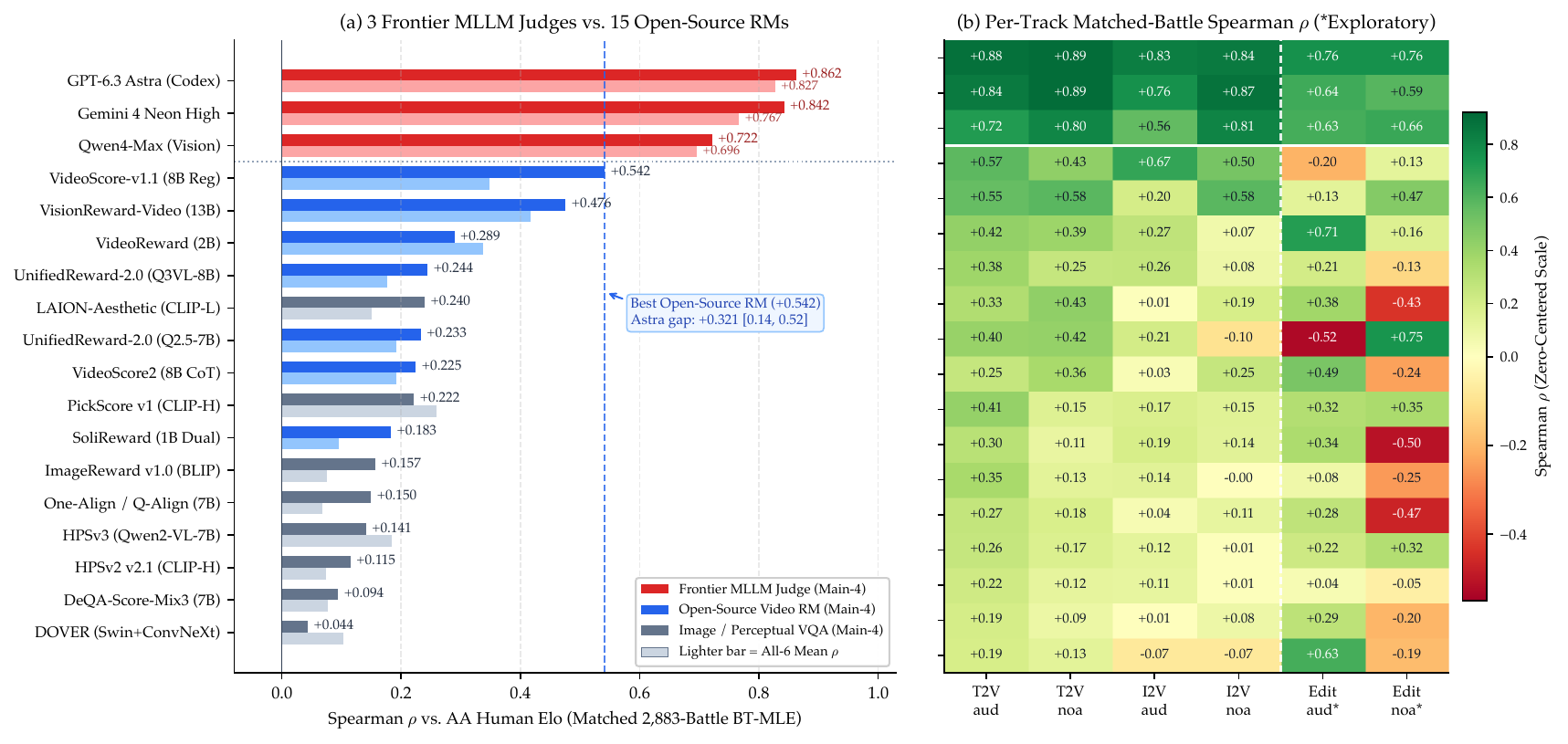}
\caption{Full 18-evaluator benchmark on the common 2,883-battle cross-generator schedule (matched same-prompt BT-MLE). \textbf{(a)} Frontier MLLM judges (red) exceed the best primary open-source RM (VideoScore-v1.1, $+0.542$) by $+0.180$ to $+0.321$ Main-4 $\rho$. \textbf{(b)} Zero-centered heatmap across all six tracks (*exploratory, $n=12, 10$).}
\label{fig:mllm_master}
\end{figure}

\subsection{Key Empirical Findings and Paired Statistical Tests}

\begin{figure}[t]
\centering
\includegraphics[width=\linewidth]{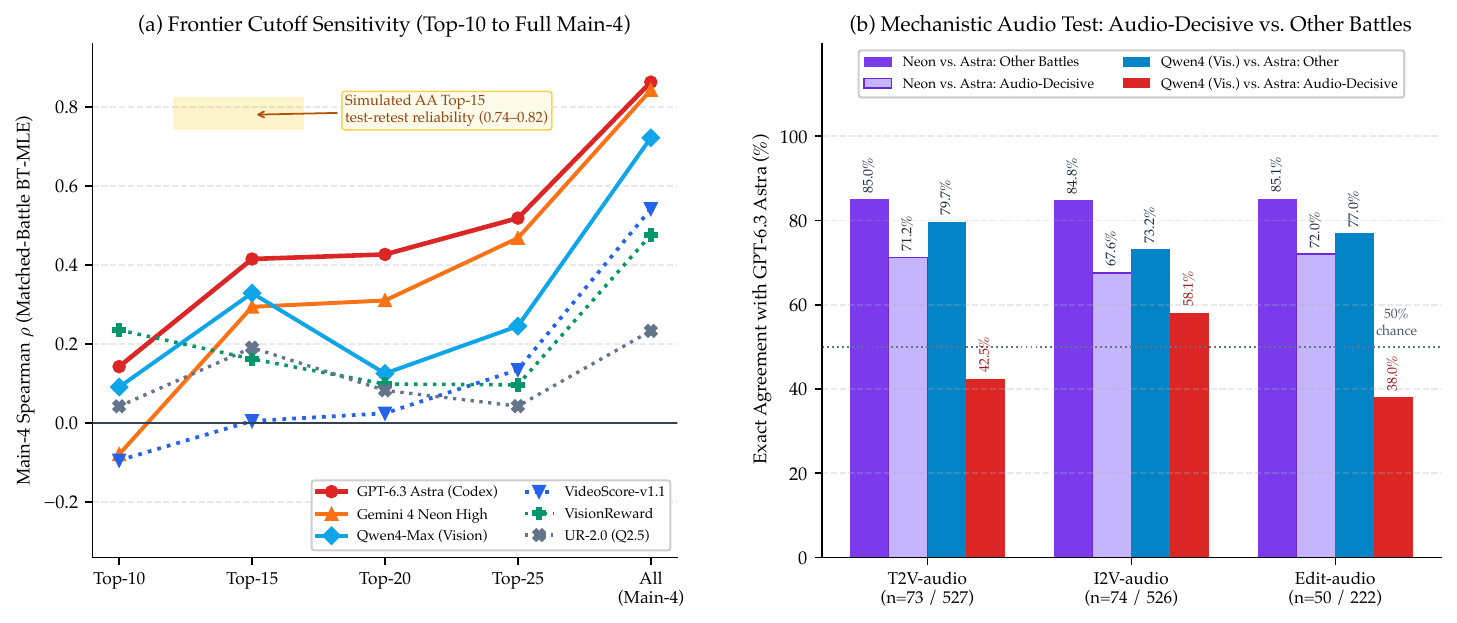}
\caption{\textbf{(a)} Frontier cutoff sensitivity (matched same-prompt BT-MLE): GPT-6.3 Astra sustains higher correlations across Top-15, Top-20, and Top-25 than all 15 open-source RMs, though most systems weaken near Top-10 and stay below AA's simulated Top-15 test-retest reliability ($0.74$--$0.82$). \textbf{(b)} Mechanistic audio test (full 0--100\% scale): on With-Audio battles where Astra's verdict follows \texttt{audio\_winner} against \texttt{visual\_winner}, vision-only Qwen4-Max drops $15$--$39\text{ pp}$ to $38.0\%$--$58.1\%$, vs.\ $13$--$17\text{ pp}$ for audio-capable Gemini 4 Neon ($67.6\%$--$72.0\%$).}
\label{fig:mllm_diag}
\end{figure}

Table~\ref{tab:mllm_judge} and Figures~\ref{fig:mllm_master}--\ref{fig:mllm_diag} establish five calibrated findings:

\begin{enumerate}[leftmargin=1.5em,itemsep=0.25em]
    \item \textbf{Substantial advantage of pairwise MLLM judges over open-source RMs.} On the common 2,883-battle schedule, GPT-6.3 Astra reaches Main-4 $\rho = \mathbf{+0.862}$ ($\text{Acc}_{\text{sig}} = 88.6\%$, All-6 $+0.827$), exceeding the strongest matched open-source RM (VideoScore-v1.1, $+0.542$) by $\Delta\rho = \mathbf{+0.321}$ (95\% shared-generator CI $[+0.138, +0.516]$, $P = 1.000$; $+0.257$ even over the best post-hoc head \texttt{vs1\_vq}). Gemini 4 Neon ($+0.842$; $+0.301$ $[+0.129, +0.493]$) and vision-only Qwen4-Max ($+0.722$; $+0.180$ $[+0.008, +0.372]$) also significantly beat all primary open-source baselines. Subsampling 600 battles lowers some RM scores (e.g., SoliReward $+0.382 \to +0.183$), confirming the need for matched-schedule evaluation.

    \item \textbf{Astra vs.\ Neon: similar model-level ranking, small per-battle edge for Astra.} On Main-4 correlation, GPT-6.3 Astra ($+0.862$) and Gemini 4 Neon ($+0.842$) show no statistically resolved difference ($\Delta\rho = +0.020$, CI $[-0.024, +0.067]$, $P = 82.6\%$). On battle-level AA consistency across $n = 2{,}292$ battles with $|\Delta\text{Elo}| \ge 30$, Astra ($79.5\%$) edges Neon ($77.4\%$; exact McNemar $p = 0.008$; prompt-cluster bootstrap $+2.12\text{ pp}$, CI $[+0.36, +3.91]\text{ pp}$), and both far exceed Qwen4-Max ($70.7\%$), VideoScore-v1.1 ($62.3\%$), and VisionReward ($59.7\%$).

    \item \textbf{Reference conditioning and audio do not explain the full gap.} Astra's margin over the best per-track open-source RM (full-pair BT) is nearly flat across all four Main-4 tracks: $+0.216$ on \texttt{T2V-noaudio} (where \emph{neither} reference image $I_0$ nor audio exists), $+0.233$ on \texttt{I2V-noaudio}, $+0.206$ on \texttt{T2V-audio}, and $+0.193$ on \texttt{I2V-audio}. Thus, reference inputs and audio alone cannot account for the MLLM advantage; the remaining bundled factors (pairwise elicitation, visual perception, rubric design, and model scale) cannot be isolated individually from this observational comparison.

    \item \textbf{Mechanistic evidence on audio perception (Figure~\ref{fig:mllm_diag}(b)).} Across Main-4, Neon beats vision-only Qwen4-Max by $\Delta\rho = +0.121$ (CI $[+0.040, +0.220]$), and Qwen4-Max drops $-0.168$ ($[-0.367, -0.010]$) from silent to audio tracks (difference-in-differences $-0.154$ vs.\ Astra). Direct mechanistic evidence comes from the $197$ With-Audio battles where Astra's overall verdict followed \texttt{audio\_winner} \emph{against} \texttt{visual\_winner}: vision-only Qwen4-Max drops $15$--$39\text{ pp}$ to $\mathbf{38.0\%\text{--}58.1\%}$ agreement with Astra (vs.\ $73.2\%$--$79.7\%$ otherwise), whereas audio-capable Neon drops only $13$--$17\text{ pp}$ to $67.6\%$--$72.0\%$ (overall 6-track Astra--Neon agreement $84.5\%$). Audio terms appear in $87.9\%$ (Neon) and $60.3\%$ (Astra) of With-Audio rationales vs.\ $7.3\%$ (Qwen4-Max).

    \item \textbf{Higher frontier point estimates, but persistent small-margin uncertainty (Figure~\ref{fig:mllm_diag}(a)).} GPT-6.3 Astra leads all 18 evaluators at Top-15 ($+0.415$; $\ge +0.36$ on all four tracks), Top-20 ($+0.427$), and Top-25 ($+0.518$). However, every single-track Top-15 CI still spans zero at $n=15$, and most systems weaken near Top-10 (Astra $+0.143$). On the exploratory Video Editing tracks ($n=12, 10$), Astra likewise leads ($+0.757 / +0.758$) ahead of Neon ($+0.643 / +0.588$) and Qwen4-Max ($+0.629 / +0.661$), though small-$n$ CIs remain wide.
\end{enumerate}

\section{Conclusion}
\label{sec:conclusion}

We benchmarked 15 open-source reward and quality models alongside 3 frontier pairwise MLLM judges across 3,915 videos from 50 generators and 113 unique prompts against 6 Artificial Analysis leaderboards under unified same-prompt BT-MLE. Three main takeaways emerge:
\begin{itemize}[leftmargin=1.4em,itemsep=0.25em]
    \item \textbf{Native video RMs lead open-source baselines, with task specialization:} Continuous regression (VideoScore-v1.1, $+0.567$) and checklist models (VisionReward-Video, $+0.528$; All-6 $+0.447$) clearly outperform image scorers and perceptual quality models, while avoiding the latency and ceiling saturation of VideoScore2.
    \item \textbf{Frontier MLLM judges substantially outperform open-source RMs:} On the common 2,883-battle schedule, GPT-6.3 Astra ($+0.862$) and Gemini 4 Neon ($+0.842$) exceed the best matched open-source RM by $+0.30$--$+0.32$ Main-4 $\rho$. This margin persists even on silent \texttt{T2V-noaudio} ($+0.216$), while vision-only Qwen4-Max drops to $38\%$--$58\%$ agreement on audio-decisive battles, confirming both strong multimodal judging gains and the necessity of native audio perception.
    \item \textbf{Frontier discrimination remains challenging, motivating offline distillation:} Fine-grained ranking within the narrow Top-15 frontier remains statistically uncertain for all evaluators. Nevertheless, the high ranking fidelity and $84.5\%$ cross-family agreement of audio-visual frontier judges motivate distilling reference- and audio-conditioned pairwise preferences offline into fast student reward models for online RL.
\end{itemize}

\clearpage
{\small
\setlength{\bibsep}{3.0pt}
\bibliographystyle{plainnat}
\bibliography{references}
}

\clearpage
\appendix
\section{Pairwise Evaluation Protocol and Prompt Template}
\label{app:prompts}

\paragraph{Schedule construction.}
For each Main-4 track, we sample $600$ same-prompt battles via a deterministic greedy degree-balancing algorithm that iteratively selects the least-represented generator pairs while spreading coverage evenly across prompts ($26$--$31$ battles per generator). For Editing tracks, we enumerate all cross-generator same-prompt pairs ($272$ in \texttt{Editing-audio}; $211$ in \texttt{Editing-noaudio}). Candidate identities are hidden and A/B slot ordering is randomized independently per battle.

\paragraph{Normalized prompt template (GPT-6.3 Astra and Gemini 4 Neon).}
Both audio-visual judges receive matching task criteria and structured JSON output schemas. Below is the normalized \texttt{T2V-audio} prompt template and schema fields; on I2V tracks the prompt supplies the reference starting image $I_0$ with a \emph{Reference image fidelity \& identity preservation} criterion, on Editing tracks it supplies the source video $V_0$ with \emph{Edit execution} and \emph{Source preservation} criteria, and on silent tracks the audio criterion is replaced with an explicit visual-only instruction.

\begin{minipage}{\linewidth}
\begin{lstlisting}
You are a blind human-preference judge for a Text-to-Video (with native audio) Arena.
1. Inspect BOTH videos carefully against the prompt below.
2. Decide which video a human evaluator would prefer overall, considering:
   - Prompt & instruction adherence (events, subjects, timing, style, camera)
   - Visual quality, temporal coherence, and physical realism
   - Audio quality, realism, and audio-visual synchronization
3. Be decisive: choose "A" or "B" whenever one video is even moderately better overall;
   only choose "tie" if genuinely indistinguishable.
4. Return structured JSON:
   {"winner":"A"|"B"|"tie", "confidence":"high"|"medium"|"low",
    "alignment_winner":"A"|"B"|"tie", "visual_winner":"A"|"B"|"tie",
    "audio_winner":"A"|"B"|"tie", "reason":"brief justification"}
=== GENERATION PROMPT ===
<prompt_text>
\end{lstlisting}
\end{minipage}

\paragraph{Vision-only adaptation (Qwen4-Max).}
Because the native \texttt{video\_url} API processes visual frames without audio, Qwen4-Max shares the same visual, alignment, reference-fidelity, and decisiveness criteria (\texttt{temperature=0.2}) while omitting the audio criterion and \texttt{audio\_winner} output field.

\end{document}